\documentclass[letterpaper,10pt,conference]{ieeeconf}
\IEEEoverridecommandlockouts
\usepackage{amsmath,amssymb}
\usepackage{graphicx}\usepackage{booktabs}
\usepackage{multirow}
\usepackage{algorithm}
\usepackage{algpseudocode}
\usepackage{xcolor}
\usepackage{url}
\usepackage{microtype}

\title{\LARGE \bf A Modular and Auditable Policy-to-Controller Contract for Learned Residual Motion on Industry Robot
}

\author{Yichen Jiang, Tian Lyu, Hong Cheng, Jinzheng Dai, Zhi Zeng,\\
Qingwei Ji, Caiyan Qin, Alois Knoll, Fan Mo}

\begin{document}
\maketitle
\thispagestyle{empty}
\pagestyle{empty}

\begin{abstract}
Learning-based seam tracking remains vulnerable to the sim-to-real gap, where policies that perform reliably in simulation may fail when deployed on physical robots. Observation fields, task-space actions, coordinate frames, units, timing, command freshness, and controller ownership are often specified by different software layers. We present ABBpy as a modular, auditable, executable, and measurable policy-to-controller contract for executing a learned residual policy on an ABB robot. The contract fixes a Compact18 observation, bounded seam-frame residuals, sequence and acknowledgement semantics, watchdog handling, and an ABB RAPID controller-side task with a blocking linear \texttt{MoveL} path; Robot Web Services (RWS) is used for supervision and state acquisition. In a matched 105-episode simulation evaluation, the selected DreamerV3 checkpoint obtains 3.284~mm RMSE, compared with 2.585~mm for a proportional-derivative (PD) feedback reference and 2.578~mm for a behavior-cloned PD (BC-PD) policy. Deterministic offline replay detects all 13 malformed payloads with guards enabled and accepts all 13 when the guards are removed. Previously collected ABB IRB1410/IRC5 evidence contains nine non-welding cold-run episodes with 0.0568~mm macro RMSE, 0.1103~mm macro P95 error, and 0.2413~mm maximum recorded error. The mean inverse Active host period is 11.84~Hz, so the configured 25~Hz timing contract is not satisfied. These results support a modular and auditable deployment boundary under the tested protocol. The DreamerV3 policy is used as a deployment case rather than as a superior control method, and the study does not establish industrial safety certification, visual seam perception, welding-quality validation, or a verified 25 Hz physical execution path.
\end{abstract}

%CCCC 本章主旨：从学习策略跨越工业控制器边界时的语义断裂出发，提出 ABBpy policy-to-RAPID execution contract，并用受控仿真、离线回放和既有 ABB 证据限定可验证结论。

\section{Introduction}
\label{sec:introduction}

%%% 研究背景：说明学习策略能够学习修正行为，但工业 seam tracking 还受几何、标定和执行时序约束。
Learning-based controllers can learn corrective behaviour from demonstrations, interaction, or imagined rollouts~\cite{ross2011dagger,hafner2023dreamerv3}. Sim-to-real methods reduce visual, dynamic, and control mismatch through randomization, real-data adaptation, and residual control~\cite{tobin2017domain,chebotar2019closing,johannink2019residual}. In an industrial seam-tracking deployment, however, a learned action is not consumed directly by the robot mechanics. It must be interpreted relative to a geometric reference, coordinate frame, unit convention, controller state, and execution clock. A policy can therefore behave correctly in its training environment while its output becomes ambiguous at the robot interface.

%%% 部署断裂：指出 checkpoint 不是可直接执行的工业机器人程序，并解释错误来源。
Nevertheless, a policy checkpoint that is valid in simulation is not, by itself, an executable industrial robot program. The observation received by the policy must preserve field order, frame meaning, units, and normalization; the proposed action must remain finite, bounded, fresh, and associated with the correct episode state. The transport and controller must also agree on sequence, acknowledgement, timeout, and motion ownership. If one of these meanings changes between the simulator, Python runtime, transport layer, and RAPID task, an unsuccessful run may reflect a policy error, an observation mismatch, a frame or unit conversion, a stale command, or a controller-state transition. Without a shared boundary record, these causes are difficult to distinguish or replay.

%%% 研究缺口：说明现有集成和运行时工作尚未定义统一的 learned-policy execution contract。
Industrial integration, runtime-assurance, and reproducible-deployment studies provide connectivity, monitoring, fallback, or simulation-to-physical workflows~\cite{he2023plug,diprasetya2023abbros,yuwono2025agile,desai2019soter,zhang2024kuberos}. These works establish important components of a deployment stack, but they generally leave the learned-policy interface and controller-side execution semantics to the application. They do not, by themselves, define one executable contract that specifies observation semantics, action frame and units, freshness, controller-side motion ownership, rejection behaviour, and provenance in the same testable boundary.

%%% 核心问题：聚焦 policy semantics 能否在 controller-owned motion 中被保持并被审计。
The central question is whether a unified interface contract can preserve policy semantics through controller-owned motion, reject malformed or stale commands before they become motion primitives, and distinguish policy errors from deployment-boundary errors during physical execution.

%%% 本文方案：区分 portable interface semantics 与 ABB-specific realization，并解释两者如何衔接。
To address this question, ABBpy defines a policy-to-controller execution contract with a portable semantic layer and an ABB policy-to-RAPID realization. The portable layer specifies the observation schema, frame and unit identity, action admission rules, command freshness, failure semantics, and provenance fields. In the tested realization, ABBpy validates the proposed residual and sends only admitted payloads through a dedicated TCP socket; a RAPID task performs the controller-side checks, retains sole motion ownership, executes blocking \texttt{MoveL}, and returns an acknowledgement or structured rejection. Robot Web Services (RWS)~\cite{ABB_RWS} supplies supervision and state acquisition, but does not write the active motion command.

%%% 自定义任务动机：说明受控 task-space task 用于暴露部署故障，而不是新的通用 benchmark。
The boundary is evaluated on a controlled task-space trajectory-tracking task designed to expose deployment semantics. Each episode combines seam-local geometry with a compact 18-dimensional observation representation (Compact18), a bounded residual action, progress, tracking error, and previous-action context. Because the frame, unit, normalizer, sequence, and watchdog rules are explicit, corresponding faults can be injected and traced to a contract element. The task is therefore a controlled deployment testbed, not a general-purpose welding benchmark.

%%% 证据概览：概述统一仿真、offline replay、stress/OOD 和既有 ABB batch，并说明每类证据回答的问题。
The evaluation follows an evidence chain rather than a single policy leaderboard. A unified complete-episode evaluator tests whether different policy instances share the same observation and action boundary; deterministic replay tests rejection and acknowledgement semantics; residual and representation diagnostics isolate interface-sensitive factors; stress and explicit simulation OOD tests expose failure regions; and previously collected ABB IRB1410/IRC5 cold-run records test bounded execution on the target controller. Standard DreamerV3 is used as a frozen no-delay policy instance. The hardware batch contains one fixed trajectory per seam family, repeated three times, under a known geometric reference.

%%% 创新与审计含义：分别解释 executable、auditable、measurable，而不是堆叠形容词。
The contribution is an interface-level execution contract rather than a new policy architecture. The boundary is executable because both ABBpy and the RAPID task validate schema, frame, units, finite values, bounds, freshness, and controller state before motion is admitted. It is auditable because each proposed command can be linked to the observed state, acknowledgement or rejection, timing record, and failure code; it is measurable because the same boundary is evaluated with tracking, completion, timing, replay, and provenance outcomes. These records establish traceability and replayability for the tested implementation, but do not constitute independent safety certification.

%%% 贡献总结：每条 contribution 对应一个可测组件和证据来源。
The main contributions are:
\begin{itemize}
    \item an auditable and executable policy-to-controller contract, realized through ABB policy-to-RAPID execution, that fixes observation fields, action frames, units, bounds, freshness, normalizer identity, controller-side motion ownership, failure semantics, and provenance;
    \item a controlled trajectory-tracking testbed and unified evaluator for matched policy, residual-boundary, perturbation, and fault comparisons under complete-episode statistics; and
    \item an ABBpy realization evaluated through malformed-payload replay, simulation ablations, robustness stress tests, and previously collected ABB hardware records, with each evidence type kept separate.
\end{itemize}

%%% 范围边界：按 policy、process、runtime 三层说明证据能支持什么，避免连续堆叠 not ...。
The claims are limited to the evaluated execution boundary and the specified ABB protocol. DreamerV3 is treated as a frozen policy instance, while Compact18 is examined through a world-model diagnostic; these experiments do not establish policy-level superiority. The hardware records use a known geometric reference and non-welding cold runs, so they establish bounded tracking feasibility rather than calibrated visual seam perception or welding-process quality. The reported 11.84~Hz value is the inverse of the measured active host period, not a verified 25~Hz physical control rate, and the application-level guards are not a substitute for industrial safety certification. Delay-aware and factorized world models remain outside the current method.
%CCCC 本章主旨：按“已有工作解决什么、部署边界仍缺什么、ABBpy 固定哪个设计决策”组织相关工作，突出本文是 industrial deployment/interface study，而非 Dreamer 算法论文。\section{Related Work}
\label{sec:related}

%% 学习控制：限定 BC、DAgger 和 Dreamer 在本文中的 baseline 角色。
\subsection{Learning for Robot Control}

%%% 模仿学习：说明 BC/DAgger 解决 policy learning 与 covariate shift，而不是 controller-boundary 语义。
Behavior cloning (BC) learns an observation-to-action mapping from demonstrations, whereas DAgger~\cite{ross2011dagger} reduces closed-loop covariate shift by aggregating expert labels on states visited by the learned policy. These methods address how a policy is trained and updated; they do not define how an action is admitted by an industrial controller. BC and a one-iteration DAgger policy are therefore used here as model-free reference cases under the same observation, action, and evaluator protocol.

%%% 世界模型：将 DreamerV3 限定为 frozen no-delay policy instance，并解释证据边界。
World-model reinforcement learning improves a policy through imagined rollouts generated from learned latent dynamics. DreamerV3 is a representative example~\cite{hafner2023dreamerv3}. In this study, a frozen graph-off, no-delay DreamerV3 checkpoint is used as one policy instance with the same Compact18 task-space contract. Its architecture is unchanged, and the available experiments are used to test deployment semantics rather than to claim general sample efficiency, convergence speed, or algorithmic superiority.

%% sim-to-real 与 residual：说明这些工作与 execution boundary 互补。
\subsection{Sim-to-Real and Residual Control}

%%% sim-to-real：概括 domain randomization、real-data adaptation 和 residual control。
Sim-to-real methods address visual, dynamic, and control mismatch through domain randomization, real-world adaptation, or residual control~\cite{tobin2017domain,chebotar2019closing,johannink2019residual}. They primarily change the training distribution, the dynamics model, or the decomposition between a nominal controller and a learned correction. Digital-twin-based frameworks have also enabled learning and validation of robot decision models in simulation before physical deployment~\cite{Mo2025DigitalTwin}. ABBpy addresses the complementary post-training question: once a policy is selected, how are observation semantics, action frames and units, freshness, motion ownership, and evidence records enforced at execution?

%%% residual boundary：说明 bounded residual 是 execution design，不是算法优越性。
Here, residual control is an execution design choice rather than a new policy objective. A nominal geometric reference supplies the feed, while the learned controller supplies bounded tangent and lateral corrections. The residual ablation changes only this action-admission boundary under matched simulation conditions, so its purpose is to expose interface sensitivity rather than to establish physical safety or controller superiority.

%% 工业接口与运行时部署：比较 connectivity、runtime assurance、reproducibility 与本文 contract 的差异。
\subsection{Industrial Robot Interfaces and Runtime Deployment}

%%% middleware：说明多厂商 middleware 解决 connectivity，但不固定 learned-policy payload 语义。
Industrial middleware provides reusable mechanisms for coordinating heterogeneous robots and sensors. He \emph{et al.} use Robot Raconteur for a plug-and-play multi-vendor architecture~\cite{he2023plug}. This work addresses connectivity and component coordination. It does not, by itself, fix the field order, units, freshness rules, or controller-side rejection semantics of a learned-policy payload.

%%% ABB/ROS：说明 ABB 集成工作证明 workflow 可行，但不等同于 auditability。
Diprasetya \emph{et al.} study ABB--ROS integration through OPC UA and virtual-controller workflows using EGM and RWS~\cite{diprasetya2023abbros}. Yuwono \emph{et al.} combine ABB manipulators, 3-D vision, ROS, and containerized deployment~\cite{yuwono2025agile}. These studies show how an ABB workflow can be connected and reproduced across software components. ABBpy addresses a different question: when is a policy action admissible, which component owns the resulting motion, and which records show whether the command was accepted, rejected, or timed out?

%%% motion ownership：将 SOTER 与 KubeROS 放入相邻但不同的 runtime concerns，并限定 ABBpy 层级。
Runtime-assurance work such as SOTER uses monitored safety structure and fallback mechanisms for systems that include uncertified high-performance components~\cite{desai2019soter}. KubeROS focuses on reproducible deployment of robotic software from simulation to physical systems at scale~\cite{zhang2024kuberos}. ABBpy is narrower and complementary: it defines the command protocol and controller-side motion ownership at the policy-to-controller boundary. The RAPID task is the sole motion owner, while external Python code validates commands without issuing competing motion primitives during active execution. This application-layer contract does not replace RAPID, IRC5 safety functions, emergency stops, guarded-cell interlocks, or real-time fieldbuses.

%% 焊接与视觉：承认 welding literature 的价值，明确本文只验证 known-geometry cold run。
\subsection{Vision-Aided Welding and Task Positioning}

%%% welding survey：说明相关工作关注 calibration、seam localization、position guidance 和 tracking compensation。
Vision-aided welding research addresses calibration, seam localization, position guidance, and tracking compensation~\cite{lei2020visionwelding,wu2022teachingfree}. These studies motivate explicit geometry and coordinate frames. Their primary evaluation target is welding guidance or process accuracy, whereas the present work evaluates whether a learned command retains its meaning at the controller interface.

%%% perception studies：将检测工作定位为 future visual front end。
Recent studies investigate weld-image segmentation, seam inspection, keypoint extraction, and laser-seam detection~\cite{davilaIniesta2025gmaw,zhao2024yolov8sseg,zhao2024deepkp,ali2023weldseam}. They are relevant to a future calibrated visual front end. The present evaluation uses a known geometric reference and records camera frames only as auxiliary data; its hardware evidence consequently concerns bounded non-welding tracking, not visual seam perception or welding quality.

%% 定位：收束本文 contribution、证据范围和 portability boundary。
\subsection{Positioning}

%%% 研究定位：把 novelty 定义为 interface-level contract，并解释 modular、auditable、executable、measurable 如何落地。
The unresolved issue is not the absence of another policy architecture, but the lack of a single boundary at which policy meaning and controller responsibility are made testable together. ABBpy separates portable interface semantics from the ABB policy-to-RAPID realization. The adapter and RAPID task jointly validate the payload, the controller retains motion ownership, and linked command--state--outcome records make the execution path replayable and measurable. Evidence is reported for the tested IRB1410/IRC5 protocol; portability is claimed at the interface-semantic level, while hardware behavior remains specific to the controller, transport, calibration, timing, and safety configuration. Standard DreamerV3 is a deployment case, not the algorithmic contribution.

%CCCC 本章主旨：先形式化 controlled trajectory-tracking testbed，再按信息流定义 Compact18、bounded residual、RAPID motion ownership、guards 和 provenance，使每个模块都对应一个可审计的部署失败模式。
\section{Auditable Policy-to-Controller Contract}
\label{sec:method}

%% Task formulation：定义自定义任务的几何、输入、输出和限制，说明它是 deployment testbed 而非通用 benchmark。
\subsection{Controlled Task Formulation}

%%% 任务对象：定义 seam curve、局部 frame、参考目标和 tracking error。
We formulate a controlled task-space trajectory-tracking task for auditing learned-policy deployment. Let $\gamma(\rho)\in\mathbb{R}^{3}$ denote a reference seam parameterized by progress $\rho\in[0,1]$. At progress $\rho_t$, the local seam frame is $F_t=[\tau_t,\ell_t,n_t]\in SO(3)$, where $\tau_t$ is the tangent and $\ell_t,n_t$ are the lateral and normal directions. The nominal target is $\mathbf{x}_t^\star=\gamma(\rho_t)$, and the measured task-space error is $\mathbf{e}_t=\mathbf{x}_t-\mathbf{x}_t^\star$. We use $d_t$ for the scalar cross-track component reported to the policy.

%%% testbed 设计：说明 Compact18、bounded residual、progress 和 fault injection 为什么能暴露部署问题。
The testbed exposes the boundary between a policy and a controller by combining seam-local geometry, a fixed Compact18 observation, bounded residual actions, progress and tracking-error signals, previous-action context, and explicit frame, unit, normalizer, sequence, and watchdog fault cases. The task is designed to reveal interface and execution failures; it is not presented as a general-purpose welding benchmark.

%%% 范围限制：明确没有真实视觉噪声、焊接过程和焊缝质量验证。
The current task uses a known geometric reference. It does not include a calibrated visual seam estimator, a molten-pool process model, welding energy, or a weld-quality label. Real visual noise, calibration drift, and process disturbances remain outside the completed evidence.

%% Contract overview：给出系统闭环和唯一运动所有权，作为后续所有实验的共同 execution boundary。
\subsection{Contract Overview}

\begin{figure*}[t]
\centering
\includegraphics[width=\textwidth]{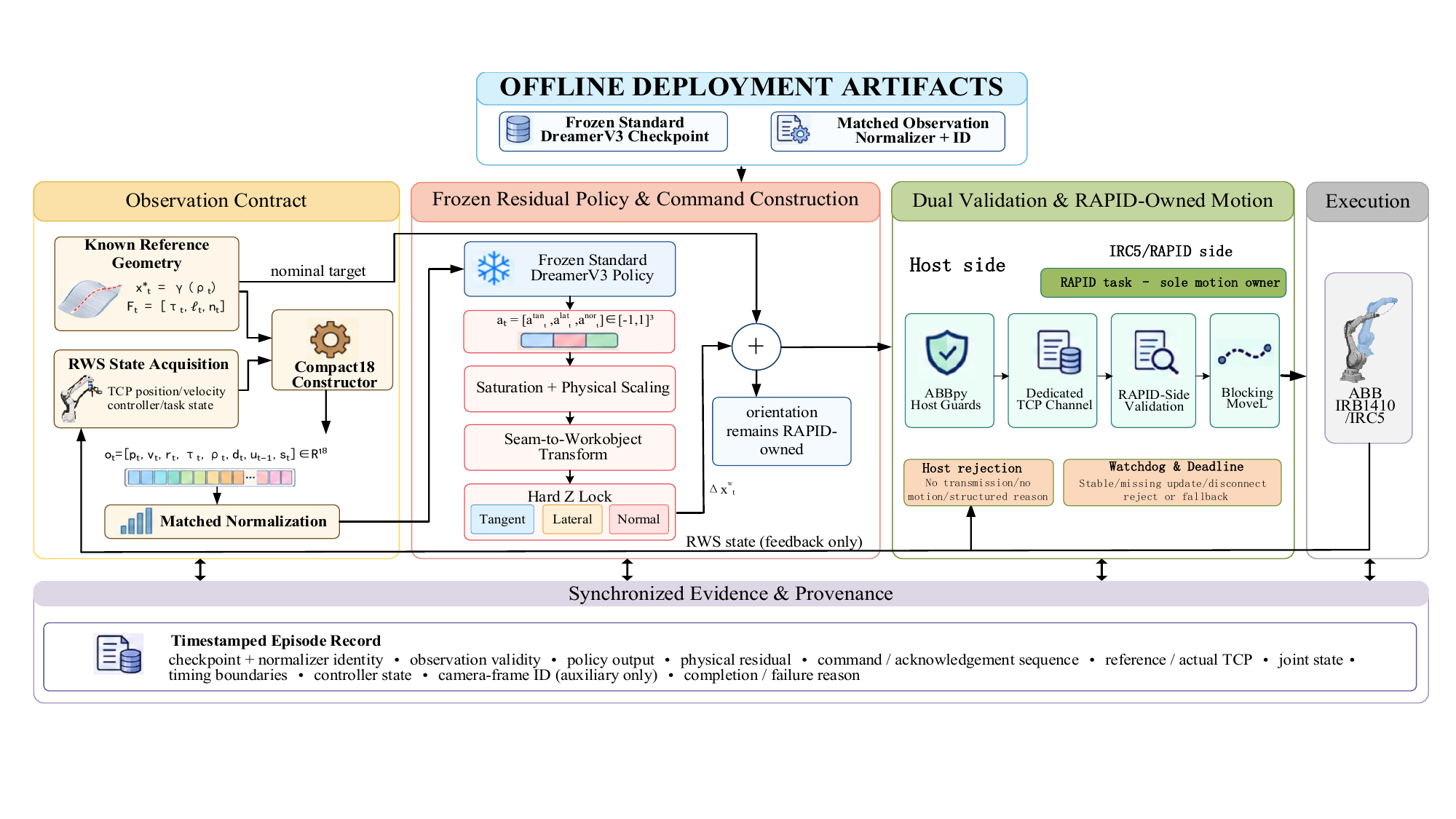}
\caption{Auditable policy-to-controller contract and ABB policy-to-RAPID realization. Portable semantics are separated from the tested ABB implementation. RWS provides supervision and state acquisition; the RAPID task remains the sole motion owner of the active blocking \texttt{MoveL} path.}
\label{fig:system_overview}
\end{figure*}

%%% 信息流：说明 offline checkpoint、online adapter、RAPID task 和 recorder 的职责边界。
The contract has four layers. Offline training produces a policy checkpoint and an observation normalizer. The online adapter constructs the contract-compliant observation and bounded action. The RAPID task validates accepted commands and retains motion ownership. The recorder links policy output, command sequence, acknowledgement, controller state, timing, and failure code in one episode record, as shown in Fig.\ref{fig:system_overview}. The contract is policy-independent at the interface level, although the active hardware evidence uses one frozen no-delay DreamerV3 residual controller.

%%% contract semantics：先在正文解释表格的五个阅读问题，再用短表头汇总 contract boundary。
Each row of Table~\ref{tab:contract_semantics} answers five questions: what is fixed, who owns it, what is admitted or returned, which failure it addresses, and what audit record is produced. ``Portable'' denotes an interface-level rule that should remain unchanged across realizations; ``ABB-specific'' denotes the tested IRB1410/IRC5 realization. ACK denotes an acknowledgement returned by the bridge or RAPID task. The table summarizes the contract boundary rather than an additional experiment.
\begin{table}[t]
\caption{Contract summary and audit records.}
\label{tab:contract_semantics}
\centering
\scriptsize
\renewcommand{\arraystretch}{1.05}
\setlength{\tabcolsep}{1.2pt}
\begin{tabular}{p{0.17\columnwidth}p{0.14\columnwidth}p{0.21\columnwidth}p{0.21\columnwidth}p{0.22\columnwidth}}
\toprule
Element & Owner & Semantics & Failure & Record \\
\midrule
Observation schema and normalizer & Adapter / evaluator & State $\rightarrow$ Compact18 & Field, frame, unit, or normalizer mismatch & Validity flags; normalizer ID \\
Bounded residual & Adapter and RAPID validation & Normalized action $\rightarrow$ bounded residual & Non-finite or out-of-range correction & Proposed/executed action; saturation \\
Sequence and freshness & TCP/RAPID bridge & Command + sequence $\rightarrow$ ACK / rejection & Stale, duplicate, or mismatched command & ACK sequence; rejection record \\
Motion ownership & RAPID task & Validated command $\rightarrow$ \texttt{MoveL} & Competing motion writers & Controller/task state; execution status \\
Watchdog and deadline & RAPID task & Freshness signal $\rightarrow$ fallback / rejection & Missing command or expired session & Deadline event; failure code \\
Supervision path & RWS client & Controller state $\rightarrow$ read-only record & Unobserved controller state & Read-only RWS RTT; state record \\
Provenance record & Recorder & Policy + command $\rightarrow$ episode record & Untraceable policy-to-command link & Checkpoint, timing, state, failure \\
\bottomrule
\end{tabular}
\end{table}

%% observation contract：定义 Compact18 的字段、单位、顺序和 normalizer，解释它针对 observation mismatch 的作用。
\subsection{Compact18 Observation Contract}

%%% 公式：给出固定 18 维 observation，并保证每个符号在段内定义。
The deployable observation is the fixed vector
\begin{equation}
o_t=[p_t,v_t,r_t,\tau_t,\rho_t,d_t,u_{t-1},s_t],
\label{eq:compact18}
\end{equation}
where $p_t,v_t,r_t,\tau_t,u_{t-1}\in\mathbb{R}^{3}$ are TCP position, TCP velocity, look-ahead target offset in the local seam frame, local tangent, and previous normalized action, respectively. The scalars $\rho_t$, $d_t$, and $s_t$ are path progress, cross-track error, and path speed. Thus the field dimensions sum to $18$.

%%% raw units：明确 Compact18 每组字段的单位、范围和 frame，避免只凭 shape 复现接口。
In the raw contract, $p_t$ and $r_t$ are expressed in metres, $v_t$ and $s_t$ in metres per second, $\tau_t$ as a unit vector, $\rho_t\in[0,1]$, $d_t$ in metres, and $u_{t-1}\in[-1,1]^3$. The position, reference, and look-ahead quantities are constructed from one calibrated common frame before projection into the local seam basis. The surface normal is used to define the basis and action transform, but it is not appended as an additional observation field.

%%% contract 语义：说明 field order、units、geometric target 和 normalizer 都属于接口，而不是训练代码细节。
The field order, physical units, geometric target definition, and normalizer identity are part of the contract. The real adapter must construct the same semantic fields as the simulator; changing a frame, unit, field order, or normalizer is a contract violation even when the resulting tensor has the expected shape.

%%% hardware 输入边界：明确 active batch 使用 known geometry，camera 只是 auxiliary evidence。
For the reported active batch, target fields are constructed from the known geometric reference and measured TCP state. Camera frames are recorded as auxiliary evidence, not used as a calibrated visual seam estimate. This separates geometric reference tracking from visual molten-pool seam detection.

%% action contract：定义 normalized action、scale、frame conversion 和 hard Z-lock。
\subsection{Bounded Residual Action}

%%% 动作公式：定义 normalized action、scale matrix 和 workobject frame conversion。
The policy emits a normalized correction
\begin{equation}
a_t=[a_t^{\mathrm{tan}},a_t^{\mathrm{lat}},a_t^{\mathrm{nor}}]\in[-1,1]^3.
\end{equation}
The adapter maps it to a physical residual with
\begin{equation}
\Delta x_t^{W}=M_t S a_t,\qquad
S=\operatorname{diag}(s_{\mathrm{tan}},s_{\mathrm{lat}},s_{\mathrm{nor}}),
\label{eq:action_contract}
\end{equation}
where $S$ contains fixed millimetre scales and $M_t$ rotates the local seam frame into the configured workobject frame. The adapter does not convert the action into an unconstrained six-dimensional pose; orientation remains owned by the RAPID motion program. In the tested RAPID realization, the server-side correction ceiling is 0.25~mm for each Cartesian component and for the Euclidean norm, the normal-component tolerance is 0.0001~mm, and the socket watchdog is 0.50~s. These are implementation parameters of the tested ABB path, not universal safety limits.

%%% active action boundary：说明 nominal feed + residual、执行分量和 Z-lock。
The commanded target is the nominal reference target plus the bounded residual. In the active protocol, tangent and lateral components are enabled and the normal component is suppressed by a hard $Z$ lock. The learned policy therefore corrects a known feed trajectory rather than generating an unconstrained complete robot trajectory.

%% runtime ownership：定义 TCP socket、blocking MoveL、RWS supervision 和 sequence/ack。
\subsection{Runtime and Motion Ownership}

%%% online loop：按触发、状态、动作、确认和反馈顺序说明运行时。
At each cycle, ABBpy loads the checkpoint and normalizer, reads the required state, constructs $o_t$, evaluates the policy, validates the output, and records the request. A dedicated TCP socket carries the accepted command to the RAPID bridge. The RAPID task validates the payload again and executes blocking \texttt{MoveL}; it returns an acknowledgement sequence and execution status before the next command is admitted.

%%% RWS 边界：明确 RWS 只负责 supervision/state acquisition，不把 RTT 当成 active control rate。
RWS is used for supervisory controller/task state and variable exchange, not as the active high-rate motion path. Each command has an episode-scoped sequence number and is accepted only when it is fresh and associated with the current execution state. The RAPID task is the single motion owner, so a generic Python client does not issue a competing motion command while the active task is running.

The ordering and rejection semantics of one online cycle are summarized in Algorithm~\ref{alg:auditable_runtime}. The host and controller both validate a command, while only the RAPID task can invoke motion. Consequently, a policy output that is numerically finite is not sufficient for execution: it must also pass the contract checks, receive a matching acknowledgement, and remain within the watchdog deadline.

\begin{algorithm}[t]
\caption{Auditable policy-to-RAPID residual execution}
\label{alg:auditable_runtime}
\footnotesize
\algrenewcommand{\algorithmicrequire}{\textbf{Input:}}
\algrenewcommand{\algorithmicensure}{\textbf{Output:}}
\begin{algorithmic}[1]
\Require Frozen policy $\pi$, normalizer $\mathcal{N}$, reference $\gamma$,
         and guard limits $\mathcal{L}$
\Ensure Episode record and accepted/rejected command status

\State Initialize episode identifier, sequence $k \gets 0$,
       previous action $u_{-1} \gets 0$, and watchdog

\While{the episode is active}
    \State Read measured TCP/controller state (RWS is read-only)
           and target $x_t^\star \gets \gamma(\rho_t)$
    \State Check state schema, frame/unit metadata, normalizer identity,
           and controller state

    \If{the state contract is invalid}
        \State Record \textsc{invalid-observation};
               invoke the configured fallback; \textbf{continue}
    \EndIf

    \State Construct
           $o_t \gets [p_t,v_t,r_t,\tau_t,\rho_t,d_t,u_{t-1},s_t]$
           and normalize $\bar{o}_t \gets \mathcal{N}(o_t)$
    \State Infer normalized residual $a_t \gets \pi(\bar{o}_t)$

    \If{$a_t$ is non-finite or outside $[-1,1]^3$}
        \State Record \textsc{invalid-action};
               invoke the configured fallback; \textbf{continue}
    \EndIf

    \State Enforce the hard $Z$ lock:
           $a_t^{\mathrm{nor}} \gets 0$
    \State Compute $\Delta x_t^W \gets M_t S a_t$ and
           $x_t^{\mathrm{cmd}} \gets x_t^\star + \Delta x_t^W$

    \If{$x_t^{\mathrm{cmd}}$ is non-finite, out of bounds,
        outside the workspace, or too fast}
        \State Record \textsc{invalid-command};
               invoke the configured fallback; \textbf{continue}
    \EndIf

    \State Increment $k$ and form payload
           $q_t \gets (\text{episode},k,x_t^{\mathrm{cmd}})$
    \State Send $q_t$ through the dedicated TCP socket
    \State RAPID rechecks schema, freshness, bounds, execution state,
           and watchdog deadline

    \If{RAPID rejects the payload}
        \State Record the rejection code and acknowledgement;
               invoke the configured fallback; \textbf{continue}
    \EndIf

    \State RAPID executes blocking \texttt{MoveL} and returns
           $(k^{\mathrm{ack}},\text{status})$

    \If{$k^{\mathrm{ack}} \neq k$ or the acknowledgement times out}
        \State Record \textsc{ack-mismatch} or \textsc{watchdog};
               invoke the configured fallback; \textbf{break}
    \EndIf

    \State Record observation, action, command, seq/ack, TCP feedback,
           timestamps, and state
    \State Update $u_{t-1} \gets a_t$
\EndWhile

\State \Return episode record
\end{algorithmic}
\end{algorithm}

%% safety guards：列出 guard 类型、watchdog 和 fallback，并明确不是 safety certification。
\subsection{Guards, Watchdog, and Recovery}

%%% guard 集合：说明 finite、schema、frame/unit、bounds、workspace、velocity 和 state checks。
Before transmission, ABBpy checks schema validity, finite values, normalizer identity, frame and unit metadata, correction magnitude, workspace bounds, velocity limits, execution mode, and episode state. The RAPID bridge repeats the relevant checks before motion. A sequence or acknowledgement mismatch is rejected rather than silently treated as a valid action.

%%% watchdog：说明 deadline event 与 structured rejection/fallback 的可观测性。
A watchdog invalidates a command when a fresh sequence is not received within the configured deadline. Rejected commands produce structured failure codes and invoke the configured fallback. These mechanisms make malformed-payload rejection, stale-command handling, and deadline events observable; they do not replace the IRC5 safety system, emergency stop, guarded cell, controller interlocks, or a site-specific risk assessment.

%% policy instances：说明 baseline、Dreamer 配置和论文不声称算法创新。
\subsection{Policy Instances}

%%% policy list：列出 unified evaluator 中的七类 policy，并说明 privileged Oracle 的作用。
The unified simulation evaluator includes zero residual, PD, Oracle, BC-PD, BC-Oracle, DAgger-I1, and Standard DreamerV3. PD is the deterministic feedback reference; zero residual is the nominal geometric feed without a learned correction; Oracle is a privileged geometric reference; BC and DAgger are imitation references. The reported Standard DreamerV3 case is a graph-off, no-delay selected checkpoint with Compact18 input, 3-D action, and a 15-step imagination horizon.

%%% contract isolation：说明所有可部署 policy 共享 adapter/backend，active hardware 只归属于 Dreamer residual。
The simulation cases share the same observation, action, adapter, and evaluator definitions. The formal active hardware batch reports only the frozen Dreamer policy as a bounded residual controller. No active ABB result is attributed to PD, BC, or DAgger without a separately archived physical run under the same protocol.

%% provenance：定义逐步记录字段和可复现统计，为后文 evaluator 和 audit evidence 铺垫。
\subsection{Evidence and Provenance}

%%% record schema：列出 episode-level 和 step-level evidence。
Each step record contains episode and trajectory identifiers, a timestamp, command and acknowledgement sequences, reference and actual TCP state, joint state, observation-validity flags, action and physical correction, timing fields, controller state, camera-frame identifier, completion state, and failure reason. The record links a checkpoint and normalizer to the exact command stream that was evaluated.

%%% statistics boundary：说明 episode 是统计独立单位，timing 命名和 offline/physical 边界。
Metrics are aggregated per complete episode; individual timesteps are not treated as independent replicates. We use the names Read-only RWS RTT, Active host period, Blocking MoveL cycle period, and Watchdog/deadline event for distinct timing boundaries. Offline replay and simulation proxies are reported separately from physical robot evidence.

%CCCC 本章主旨：先报告统一 evaluator 的 matched comparison，再报告 contract replay、residual/Compact18 diagnostics、stress/OOD failure，最后单独报告既有 ABB hardware evidence，保证每个结论都停留在对应证据边界内。
\section{Experimental Results}
\label{sec:results}

%% unified evaluator：报告共享 observation/action contract 下的完整回合比较。
\subsection{Matched Complete-Episode Evaluation}

%%% 主结果：说明共同评估条件、完成情况和 selected Dreamer 的 mean RMSE。
Under a common reset, action boundary, completion criterion, and episode-level aggregation, all seven policy cases complete the simulated episodes (Table~\ref{tab:unified}). The selected frozen DreamerV3 checkpoint obtains 3.284~mm RMSE, higher than zero residual, Oracle, PD (2.585~mm), and BC-PD (2.578~mm), but lower than BC-Oracle and DAgger-I1. This comparison verifies a shared evaluation boundary; it does not imply policy or DreamerV3 superiority.

\begin{figure*}[t]
\centering
\includegraphics[width=\textwidth]{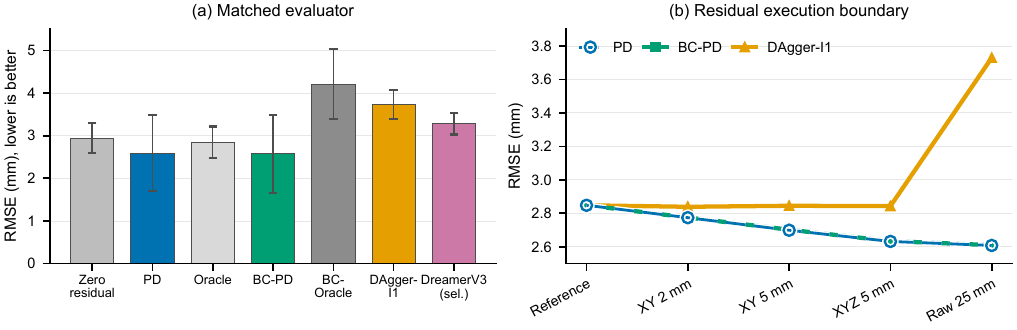}
\caption{Matched simulation results for the deployment contract. (a) Episode-level RMSE means and sample standard deviations under the unified evaluator. (b) RMSE across five residual execution modes for the simulation-only baselines labelled PD, BC-PD, and DAgger-I1. PD denotes an observation-only feedback heuristic; no PD controller was evaluated on the physical ABB robot. All values are drawn from the reported simulation cells; lower RMSE indicates smaller tracking error.}
\label{fig:matched_residual}
\end{figure*}

%%% Figure 2：汇总已有 matched comparison 和 residual ablation，不引入额外实验。
Figure~\ref{fig:matched_residual} brings together the unified comparison and residual ablation. Panel (a) shows the episode-level RMSE means and sample standard deviations from Table~\ref{tab:unified}; panel (b) shows the five residual execution modes from the residual ablation. Both panels summarize the reported simulation results rather than additional experiments.

%% contract replay 与 residual：报告 guard rejection 和 action adapter 对执行结果的影响。
\subsection{Contract Replay and Residual Execution}

%%% replay 结果：保留 13/13 对照、错误覆盖与日志完整性，并限定为 offline evidence。
With guards enabled, deterministic offline replay detects all 13 malformed payloads, with zero false accepts, 100\% structured-error coverage, and complete logs. With guards disabled, all 13 are falsely accepted while logs remain complete. The result applies to the fixed offline fault set; validation-order delay is not robot-latency evidence and the test is not a safety certification.

%%% residual 结果：报告五种模式下的 RMSE，区分 episode 与 condition，并解释策略间差异。
The 135-episode residual ablation contains five action-adapter modes. For PD, RMSE is 2.848, 2.774, 2.699, 2.632, and 2.608~mm for reference-only, bounded XY at 2~mm, bounded XY at 5~mm, bounded XYZ at 5~mm, and raw 25~mm output, respectively. BC-PD gives 2.848, 2.775, 2.702, 2.634, and 2.610~mm; DAgger-I1 gives 2.848, 2.839, 2.845, 2.843, and 3.729~mm. All 135 episodes complete.

These values characterize execution-boundary sensitivity, not physical safety or controller superiority.

%%% 表头说明：用 Case、RMSE 和 Complete 保留统计含义，把 episode、seed 和 frozen checkpoint 信息放在 caption。
The compact table uses ``Case'' for the policy instance, ``RMSE (mm)'' for the three episode-level summaries, and ``Complete'' for the completion fraction.
\begin{table}[t]
\caption{Unified complete-episode simulation results. Each policy is evaluated on 15 episodes; lower RMSE is better.}
\label{tab:unified}
\centering
\scriptsize
\setlength{\tabcolsep}{2.5pt}
\renewcommand{\arraystretch}{1.1}
\begin{tabular}{@{}lccccc@{}}
\toprule
Case & $N$ & \multicolumn{3}{c}{RMSE (mm)} & Complete \\
     &     & Mean & s.d. & P95 & \\
\midrule
Zero residual & 15 & 2.949 & 0.350 & 3.298 & 1.000 \\
PD            & 15 & 2.585 & 0.892 & 3.818 & 1.000 \\
Oracle        & 15 & 2.845 & 0.370 & 3.205 & 1.000 \\
BC-PD         & 15 & 2.578 & 0.917 & 3.834 & 1.000 \\
BC-Oracle     & 15 & 4.211 & 0.816 & 5.521 & 1.000 \\
DAgger-I1     & 15 & 3.725 & 0.343 & 4.297 & 1.000 \\
DreamerV3 (selected) & 15 & 3.284 & 0.257 & 3.742 & 1.000 \\
\bottomrule
\end{tabular}
\end{table}

%% Compact18 diagnostic：报告 representation/world-model evidence，保留 actor/critic 与 gate 限制。
\subsection{Compact18 Representation Diagnostic}

%%% matched protocol：合并 prediction error 与 evidence boundary。
Under the matched world-model-only protocol, normalized multi-horizon prediction errors are 0.809 for Full46-D absolute, 0.772 for Compact18 absolute, and 0.612 for Compact18 delta. The data split, action sequences, rewards, RSSM capacity, 300-update budget, sequence length, and batch size are fixed. No actor or critic is trained, and the compact world-model gate remains \texttt{FAIL}; the result is therefore a representation diagnostic, not policy-level or hardware-level evidence.

%% stress/OOD：区分完成回合与跟踪鲁棒性，并报告冻结策略的失败。
\subsection{Stress and Explicit Simulation OOD}

%%% combined stress：保留 165 episodes、误差和约束代理指标。
All 165 stress episodes complete under the modeled conditions. Under combined stress, RMSE is 6.140~mm for Oracle, 11.651~mm for PD, and 9.905~mm for zero residual. Their P95 values are 13.313, 23.034, and 15.680~mm, respectively, and the corresponding constraint-violation rates are 0.105, 0.171, and 0.112. Episode completion therefore does not imply low tracking error or the absence of constraint violations. The constraint measures are simplified simulation proxies, not evidence of industrial safety or real-network robustness.

%%% geometry/offset failure：明确 OOD 变换下的较大误差，不将 completion 解释为泛化成功。
The 270-episode geometry-plus-offset evaluation applies deterministic translation and rotation transforms with initial offsets of $0,\pm5,\pm10$~mm. Dreamer RMSE remains approximately 28--30~mm across the tested transforms, with high constraint-proxy violation rates despite a completion rate of 1.0. These results expose a limitation of the frozen policy rather than demonstrate robustness. Because the dataset metadata lacks a formal geometry-parameter split, this is reported as explicit simulation OOD stress and failure analysis, not strict held-out generalization.

%% hardware evidence：单独报告已有 ABB cold-run，不与 simulation/offline evidence 混写。
\subsection{Previously Collected ABB Evidence}

%%% Figure 3：真机平台与执行场景（独立图，不与误差曲线合并）。
\begin{figure}[t]
\centering
\includegraphics[width=\columnwidth]{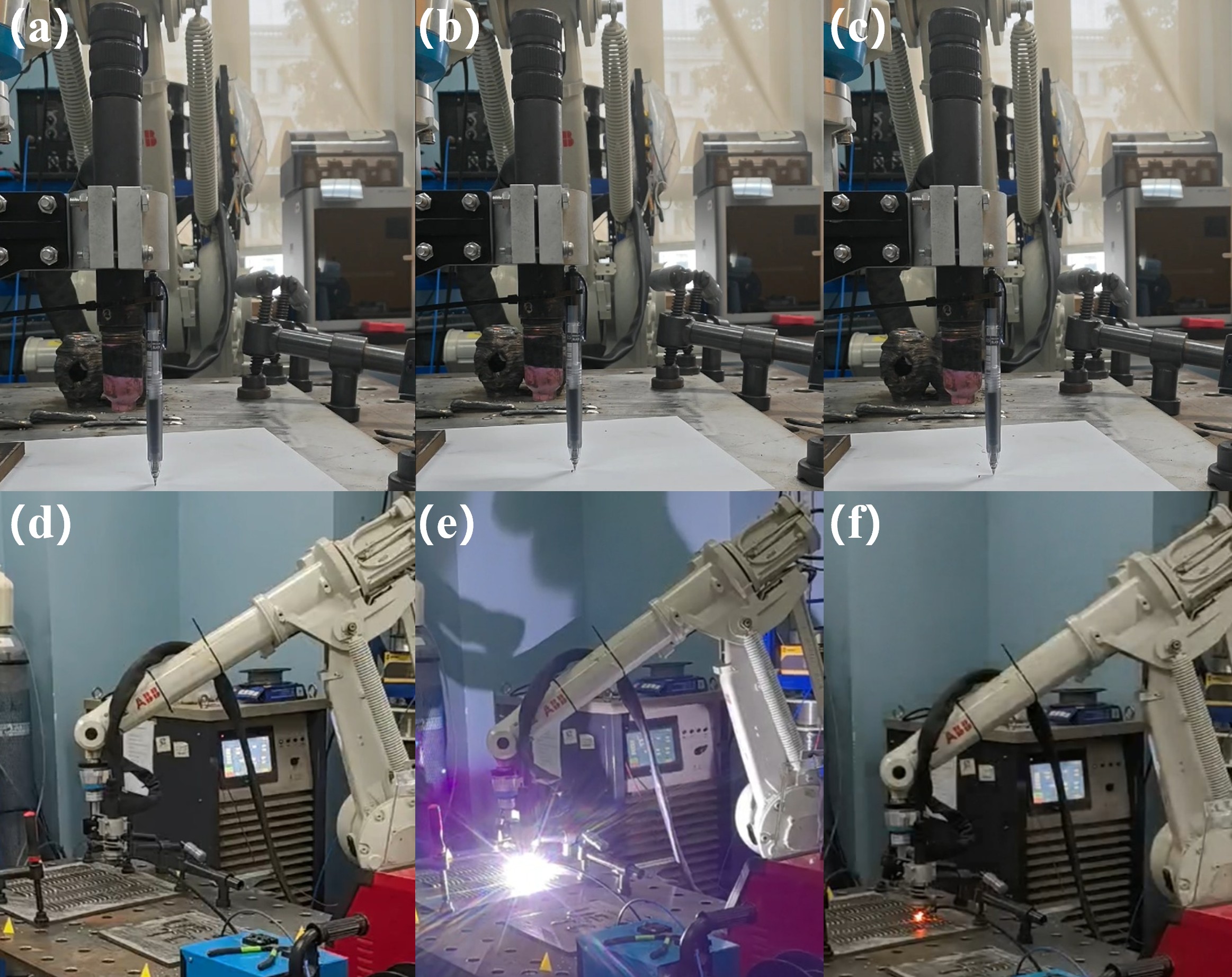}
\caption{ABB IRB1410/IRC5 platform and recorded execution contexts. The upper row documents the non-welding cold-run setup, whereas the lower welding-cell views provide application context only and are not evaluated policy runs.}
\label{fig:hardware_platform}
\end{figure}

%%% Figure 4：九个 ABB cold-run episodes 的 signed lateral TCP tracking error（独立图）。
\begin{figure*}[t]
\centering
\includegraphics[width=\textwidth]{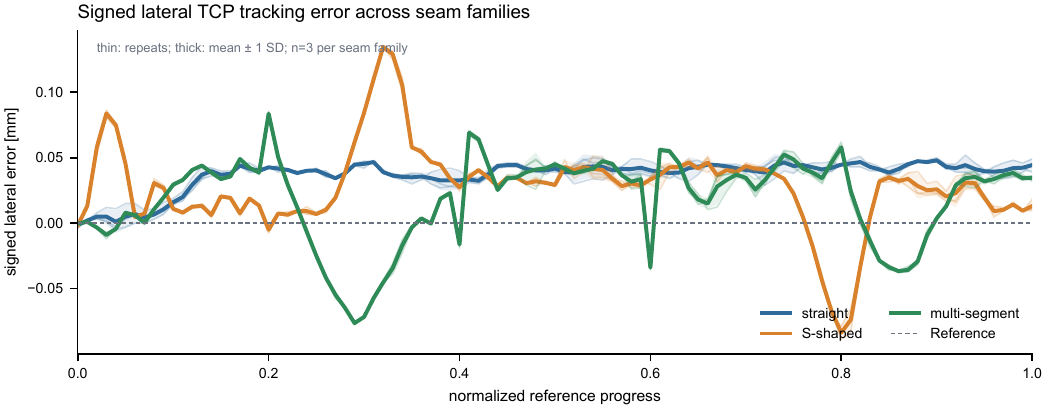}
\caption{Signed lateral TCP tracking error over normalized reference progress for the nine previously collected ABB IRB1410/IRC5 cold-run episodes. Thin curves denote individual repeats; thick curves denote the mean $\pm1$~s.d. for each seam family. The dashed zero line indicates the nominal lateral reference. This is a progress-aligned TCP tracking diagnostic under a known geometric reference, not a measurement of physical control frequency, calibrated visual seam perception, or welding quality.}
\label{fig:hardware_lateral_error}
\end{figure*}

%%% active batch：保留九次非焊接执行、固定轨迹和原有 Z-lock 表述。
The previously collected ABB IRB1410/IRC5 batch comprises nine non-welding cold-run episodes: one fixed trajectory per seam family, repeated three times. Figure~\ref{fig:hardware_platform} documents the ABB platform and recorded execution contexts, whereas Figure~\ref{fig:hardware_lateral_error} reports the signed lateral TCP tracking error over normalized reference progress for the three seam families. This is a progress-aligned tracking diagnostic, not a measurement of physical control frequency or welding quality. The frozen no-delay Dreamer policy supplies bounded tangent and lateral residuals. The nominal geometric reference supplies the feed, and a hard $Z$ lock suppresses the normal component.

%%% tracking result：保留 family、episode、macro 和 maximum 的统计层次。
The reported RMSE values for the straight, S-shaped, and multi-segment families are 0.0433, 0.0593, and 0.0677~mm, respectively. A separate fixed RAPID nominal-reference condition has a maximum error of 0.182238~mm and is not a PD-controller result. Simulation and hardware metrics are reported separately because their sampling, calibration, reference construction, and execution boundaries differ.

%%% timing：区分 mean period 与 mean inverse period，不将 host rate 写成 verified physical control rate。
The mean Read-only RWS RTT is approximately 4.07~ms, whereas the mean Active host period is 84.83~ms. The mean inverse Active host period is 11.84~Hz. This value describes the measured host path, not a verified physical control rate. The Active host period includes the blocking socket/\texttt{MoveL} interaction, and the configured 25~Hz timing contract is not satisfied.

%%% fault injection：保留七类检查与零运动/零 process I/O 的证据范围。
All seven archived active fault-injection classes pass their expected rejection or recovery checks: bad confirmation token, stale or out-of-order sequence, non-finite action, correction limit, reference workspace, missing action update/watchdog, and client disconnect. These probes execute no motion or process I/O. The application-level checks complement, but do not replace, IRC5 safety functions or a site-specific risk assessment.

%%% 表头说明：用 Metric、Value、Scope 直接区分数值和 measurement boundary，避免在表头重复长句。
The compact table reports each metric, its value, and the scope of the corresponding measurement.
\begin{table}[t]
\caption{Previously collected ABB non-welding cold-run evidence. Scope indicates the measurement boundary.}
\label{tab:hardware}
\centering
\scriptsize
\begin{tabular}{lcc}
\toprule
Metric & Value & Scope \\
\midrule
Active episodes & 9/9 complete & three families, three repeats \\
Macro RMSE & 0.0568~mm & TCP tracking \\
Macro P95 & 0.1103~mm & TCP tracking \\
Maximum error & 0.2413~mm & TCP tracking \\
Read-only RWS RTT mean & $\approx$4.07~ms & supervision \\
Active host period mean & 84.83~ms & socket + blocking \texttt{MoveL} \\
Mean inverse Active host period & 11.84~Hz & host-path boundary \\
25~Hz contract & not satisfied & timing boundary \\
Fault classes & 7/7 passed & rejection/recovery checks \\
\bottomrule
\end{tabular}
\end{table}
%CCCC 本章主旨：在不重复实验细节的前提下，回收 policy-to-controller contract 的核心能力、证据边界与后续验证方向。
\section{Conclusion and Future Work}
\label{sec:conclusion}

%% 结论：先说明 contract 的研究贡献，再说明它如何被执行和审计。
\subsection{Conclusion}

%%% 核心贡献：将 portable semantics、controller-side motion ownership 与 failure semantics 组织成可执行边界。
ABBpy defines an interface-level policy-to-controller execution contract for learned residual motion. The portable layer fixes the meaning of observations, frames, units, action bounds, freshness, and provenance. In the tested ABB policy-to-RAPID realization, the adapter and the RAPID task both admit only validated commands; the RAPID task retains sole motion ownership and returns an acknowledgement or a structured rejection.

%%% 仿真与回放证据：说明统一 evaluator 和 deterministic replay 验证的是 boundary capability，而不是 policy ranking。
Under the unified complete-episode evaluator, the selected frozen DreamerV3 checkpoint records 3.284~mm RMSE. This result documents a policy instance crossing the shared observation and action boundary; it is not used to claim algorithmic superiority. Deterministic replay detects 13/13 malformed payloads when the guards are enabled and accepts 13/13 when the guards are removed, providing a direct audit of admission and rejection semantics.

%%% 真机证据：保留既有 ABB cold-run 的完整统计范围，并明确它支持的是 bounded execution feasibility。
Previously collected ABB IRB1410/IRC5 cold runs provide bounded feasibility evidence for one frozen residual policy across nine low-speed, non-welding episodes, with one fixed trajectory per seam family and three repeats per family. The aggregate macro RMSE is 0.0568~mm, the macro P95 error is 0.1103~mm, and the maximum recorded error is 0.2413~mm. The seven archived active fault classes pass all expected rejection or recovery checks (7/7).

%%% timing boundary：区分 supervision RTT、active host period 与 physical control rate。
The mean inverse Active host period is 11.84~Hz. This quantity describes the measured socket--blocking-\texttt{MoveL} host path, whereas the read-only RWS RTT describes supervision. The configured 25~Hz timing contract is therefore not met by the recorded active path.

%%% 最终 claim：把推论限定在 specified ABB protocol、known geometry 与 tested execution semantics。
Taken together, the evidence supports a bounded claim: under the specified ABB IRB1410/IRC5 protocol, an explicit policy-to-controller boundary can make command admission, controller-side motion ownership, failure handling, and execution provenance measurable and replayable. The demonstrated capability concerns low-speed residual execution under a known geometric reference, with the policy and controller configuration held fixed.

%% 局限与未来工作：每一项 future work 对应一个当前证据尚未解决的不确定性。
\subsection{Limitations and Future Work}

%%% physical scope：说明真机证据覆盖的设备、轨迹和过程范围。
The hardware evidence comes from one IRB1410/IRC5 setup, short low-speed trajectories, and a known geometric reference. Camera frames are auxiliary records rather than a calibrated visual seam estimator, and the cold runs contain no welding-process signal or weld-quality label. These conditions delimit the demonstrated result to execution feasibility under the tested protocol.

%%% learning and representation scope：说明 frozen policy 与 Compact18 diagnostic 的证据边界。
The policy evidence uses one frozen DreamerV3 instance. The Compact18 comparison is a representation diagnostic within the specified world-model setup, so it does not by itself establish a policy-level ranking or general sample-efficiency result. A matched multi-seed evaluation on held-out policy conditions is required to resolve that uncertainty.

%%% timing and safety scope：说明 measured host path、application guards 与 controller safety 的关系。
The timing records separate read-only supervision from the active host path and do not substitute for a verified high-rate physical control measurement. Application-level guards document rejection and recovery semantics; they complement the IRC5 safety functions and a site-specific risk assessment rather than replacing them.

%%% future work：用对应的判别性实验扩展 perception、policy generalization、timing 和 portability。
Future work should add a calibrated visual front end, matched held-out multi-seed policy evaluation, an independently verified high-rate interface, and replication on a second controller. Each extension should retain the same field order, frame and unit definitions, rejection codes, motion ownership, and provenance links so that perception, policy, and deployment-boundary errors remain distinguishable.

% \section*{Acknowledgements}
% % TODO: 在投稿前由作者补充真实作者、单位、基金与致谢信息；此处不捏造任何内容。
% To be completed by the authors before submission.

\bibliographystyle{IEEEtran}
\bibliography{references}
\end{document}